# Comparing Prompting Strategies for User-Defined Multi-Issue Classification of Legal Documents with Large Language Models

Qiang Mao
*Legal Technology & Data Analytics*
*Ankura Consulting Group, LLC*
Washington, D.C. USA
qiang.mao@ankura.com

Jianping Zhang
*Legal Technology & Data Analytics*
*Ankura Consulting Group, LLC*
Washington, D.C. USA
jianping.zhang@ankura.com

Fusheng Wei
*Legal Technology & Data Analytics*
*Ankura Consulting Group, LLC*
Washington, D.C. USA
fusheng.wei@ankura.com

Han Qin
*Legal Technology & Data Analytics*
*Ankura Consulting Group, LLC*
Washington, D.C. USA
han.qin@ankura.com

***Abstract*—Legal teams routinely need to review and classify documents against a small set of issues that are defined by the user at run time, such as the clause types, risk categories, or legal questions relevant to a particular matter. Because the issue set changes from case to case, fixed-label supervised classifiers are impractical, and large language models (LLMs) offer an attractive alternative: the user writes an issue definition, and the model decides whether a document relates to zero, one, or several issues. However, it is unclear how the classification task should be posed to the model. We compare three prompting strategies for this setting, all of which require the model to return scores and written reasoning so that the output is reviewable: (1) a single multi-label prompt that returns a score for every issue, the selected issue set, and one overall analysis; (2) one independent binary prompt per issue, each returning a yes/no decision, a score, and an analysis, with the results merged afterwards; and (3) a single prompt that returns a yes/no decision, a score, and an analysis for every issue within one structured response. We evaluate the strategies on four public legal-domain datasets covering contract-fairness, data-privacy, human-rights, and pandemic-policy text, using each dataset's full test split and paying particular attention both to documents that match no issue and to documents that raise several issues at once. We report classification quality, cost and latency, how completely each strategy recovers every applicable issue on multi-label documents, and the reliability of the scores each strategy produces. No single strategy dominates: the multi-label prompt (S1) gives the best overall accuracy and the best-calibrated confidence scores but is the least likely to recover every applicable issue on documents raising several at once; the per-issue binary prompt (S2) recovers the most complete label sets at substantially higher cost and with less reliable scores; and the joint binary prompt (S3) consistently falls between the two at the same per-call cost as S1. Our results yield practical guidance for building issue-classification features in legal technology products.**

## I. INTRODUCTION

Legal work is full of classification problems: lawyers review contracts for particular risks, triage discovery documents by issue, and tag court decisions by the legal questions they address. A key feature of these tasks is that the categories are often defined by the user for the matter at hand. A reviewer may supply a list of four to eight issues, each with a short definition, and expect every document to be mapped to none, one, or several of them. A document may be relevant to no issue at all, and treating “none” as a valid answer is as important as finding the right labels.

Traditional supervised multi-label classifiers require labeled training data for a fixed label set and cannot easily adapt to new issue definitions. LLMs can follow natural-language definitions without task-specific training, which makes them a natural engine for such a system. Yet the way the task is presented to the model can change the outcome considerably. Because legal users must be able to check and trust the output, we require every strategy to return not just labels but also confidence scores and written reasoning. The strategies then differ in how the task is structured. A single multi-label prompt asks the model to weigh all issues together and choose the applicable ones, with one overall analysis; it is cheap but may lead the model to miss issues, over-assign labels, or be biased by the order of the issue list. One binary prompt per issue gives each decision the model’s full focus, with its own score and reasoning, but ignores relationships between issues and multiplies cost. A third option, which has received little systematic attention, is to ask the model to make an explicit yes/no decision with a score and reasoning for every issue within a single prompt.

This paper presents a controlled comparison of these three strategies for user-defined, small-label-space, multi-issue classification of legal documents. We make the following contributions:

- We formalize the task of classifying a document against a user-supplied issue set with the possibility of zero, one, or multiple labels.
- We compare three prompting strategies with matched outputs (multi-label with per-issue scores and an overall analysis; per-issue binary prompts; and a joint binary prompt), each returning decisions, scores, and reasoning, across four public legal-domain benchmarks.

- We analyze how each strategy handles documents with no applicable issues and how completely it recovers all applicable issues in multi-issue documents, a particularly informative metric for comparing the three strategies.
- We measure the calibration and discriminative power of the relevance scores each strategy produces against gold labels, and report how cost and latency scale with document length.
- We provide practical guidance for choosing among the three strategies based on our findings.

## II. Background and Related Work

### *A. Multi-label classification*

Multi-label learning has a long history, with standard problem transformation approaches including binary relevance, classifier chains, and label powerset [1]-[3]. Binary relevance trains an independent classifier per label and is simple and robust, but it ignores label correlations. Our strategy 1 mirrors the multi-label formulation, in which the model chooses a label set in one pass, and strategy 2 mirrors binary relevance, with independent per-label decisions. Our strategy 3 sits between them: it keeps an explicit, separately reasoned decision per label but places all decisions in a shared context so the model can see every issue at once.

### *B. Legal text classification*

Legal NLP has produced several benchmarks relevant to our setting. LexGLUE [4] bundles tasks such as ECtHR violated-article prediction, UNFAIR-ToS unfair clause detection, and EUR-LEX and SCOTUS topic classification. CUAD [5] annotates 41 clause categories in commercial contracts, and LegalBench [6] collects a broad set of legal reasoning tasks for LLMs. Domain-adapted encoders such as Legal-BERT [7] provide strong supervised baselines. Most prior work assumes a fixed label set known at training time; the user-defined issue setting we study has received comparatively little attention.

### *C. LLMs for classification and prompt design*

Instruction-tuned LLMs can perform zero- and few-shot classification [8], and intermediate reasoning can improve performance on complex tasks [9], [10]. However, LLM outputs are sensitive to prompt wording, example selection and ordering [11], [12], and to the position of options in the prompt [13]. These sensitivities matter for strategy 1, where all issues compete for attention in one list.

### *D. Confidence, calibration, and explanations*

All three strategies ask the model to output verbalized confidence scores, but they elicit them in different contexts (relative to the other issues in S1, in isolation in S2, and per issue within a shared context in S3). Prior work suggests that LLMs can express useful but imperfectly calibrated confidence [14], [15], [16], and that written rationales are not always faithful to the model's actual decision process. In legal applications, where users need to decide which documents to review closely, a usable score and a checkable explanation could be valuable, but only if they are reliable. We therefore evaluate the calibration and discriminative power of each strategy's scores against gold labels; we do not evaluate the faithfulness of the written explanations in this draft and leave that for future work.

### *E. Gap addressed by this work*

Existing studies evaluate LLM classification on fixed label sets, and rarely compare how the same task is decomposed into prompts, nor report whether a strategy recovers every applicable label on documents with more than one. We target the practical case of a small, user-defined issue set: explicit handling of "no issue applies," explicit measurement of how completely each strategy recovers every applicable issue on documents raising several at once, and we compare all three strategies side by side, since each one returns the same kind of output, including decision, score and rationale, including a new strategy that decides every issue together in a single prompt.

## III. Prompting Strategies

We compare three strategies, summarized in Table I. All share the same document text and issue definitions, and all must return a decision, a score, and reasoning, so that differences come only from how the task is structured into prompts and how the output is organized.

Strategy 1 (Multi-label, S1). One prompt contains the document and all issue definitions. The model returns (a) a score for each issue, (b) the resulting category result, meaning the list of applicable issues (empty if none apply), and (c) one overall analysis explaining the classification as a whole.

Strategy 2 (Per-issue binary, S2). For each issue, a separate prompt contains the document and only that issue’s definition (and, in a variant, all definitions as context). Each prompt returns a yes/no result, a score, and an analysis for that issue. The final label set is the union of the issues answered yes. This requires k calls per document.

Strategy 3 (Joint binary, S3). One prompt contains the document and all issue definitions. For every issue, the model returns a structured record with a yes/no result, a score, and an analysis specific to that issue. The final label set is the issues judged yes, optionally filtered by a score threshold tuned on a development set.

TABLE I. Summary of the three strategies.

| Aspect | S1: Multi-label | S2: Per-issue binary | S3: Joint binary |
| --- | --- | --- | --- |
| Calls per document | 1 | k | 1 |
| Decision output | Category list (selected issues) | Yes/no per issue, per call | Yes/no per issue, all in one response |
| Score | One per issue | One per issue, per call | One per issue |
| Reasoning | One overall analysis | One analysis per issue, per call | One analysis per issue |
| Sees all issues together | Yes | No (or optional) | Yes |
| Explicit decision per issue | No (implicit in selection) | Yes | Yes |
| Tunable score threshold | Yes | Yes | Yes |
| Expected cost | Lowest | Highest | Low to medium (longer output) |
| Main risk | Omission, order bias, over-assignment; reasoning is only holistic | Cost; ignores issue overlap; scores not comparable across calls | Long outputs; scores or reasoning may be unfaithful |

The key contrast between S1 and S3 is that both use one prompt, but S1 treats the task as choosing categories with a holistic explanation, whereas S3 forces an independent, separately reasoned decision for every issue. The contrast between S2 and S3 isolates the effect of presenting all issues in a shared context.

## IV. EXPERIMENTAL DESIGN

### *A. Research questions*

- RQ1: Which strategy gives the best classification quality, and at what cost?
- RQ2: How does each strategy handle documents with no applicable issue?
- RQ3: How completely does each strategy recover every applicable issue on documents that raise several issues at once?
- RQ4: How do document length and chunking affect each strategy?
- RQ5: Are the scores produced by each strategy well calibrated?

### *B. Datasets*

We evaluate the three strategies on four public legal-domain datasets, using each dataset's full test split except where noted. ecthr_b (from the LexGLUE benchmark [4]) contains 1,000 European Court of Human Rights case summaries, each labeled with zero or more of ten potentially violated convention articles; it is the most heavily multi-label dataset of the four, with 35.1% of cases citing two or more articles. unfair_tos (also from LexGLUE) contains 1,607 sentences drawn from online terms-of-service documents, each labeled with zero or more of eight unfair-clause types; multi-label sentences are rare here (0.9%), so this dataset mainly tests the distinction between zero and one applicable issue rather than many at once. covid19_emergency_event [17] contains English-language sentences from government legal acts, labeled with zero or more of eight exceptional-measure categories; since the English test split alone is small (81 sentences), we combine its train, validation, and test splits, giving 810 sentences (38.8% zero-label, 50.1% one-label, 11.1% multi-label). opp_115 [18], repackaged by [19], contains 697 segments of website privacy policies, each labeled with one or more of twelve data-practice categories; every segment describes at least one practice by construction, so this dataset has no zero-label documents, but it has the second-highest share of multi-label documents (16.4%) among the four.

### *C. Metrics*

**Quality:** micro-F1, macro-F1, example-based F1, per-issue precision and recall, and exact set match.

**Multi-label completeness:** on documents with two or more gold issues, the fraction of documents where every gold issue is recovered (full recall rate), and the mean per-document recall.

**Zero-label handling:** false-positive rate and exact-match accuracy on documents whose gold set is empty.

**Cost:** number of calls, input and output tokens, latency per document, and output parse-failure rate.

**Score calibration:** for all strategies, calibration of the scores (expected calibration error, reliability curves) and AUROC of scores against gold labels.

## V. RESULTS

We report results on each dataset: ecthr_b (1,000 cases), unfair_tos (1,607 sentences), opp_115 (697 segments), and covid19_emergency_event (810 sentences). All three strategies used the same single LLM.

### *A. Classification quality (RQ1)*

TABLE II. MICRO-F1 BY STRATEGY AND DATASET.

| Dataset | S1 | S2 | S3 |
|---|---|---|---|
| ecthr_b | 0.714 | 0.512 | 0.647 |
| unfair_tos | 0.440 | 0.589 | 0.508 |
| covid19_emergency_event | 0.269 | 0.310 | 0.295 |
| opp_115 | 0.724 | 0.526 | 0.673 |

No single strategy dominates across datasets (Table II; Fig. 1). On ecthr_b and opp_115, S1 attains the highest micro-F1 (0.714 and 0.724), with S3 second (0.647 and 0.673) and S2 lowest (0.512 and 0.526). On unfair_tos and covid19_emergency_event, the ranking reverses: S2 is highest (0.589 and 0.310), S3 intermediate (0.508 and 0.295), and S1 lowest (0.440 and 0.269).

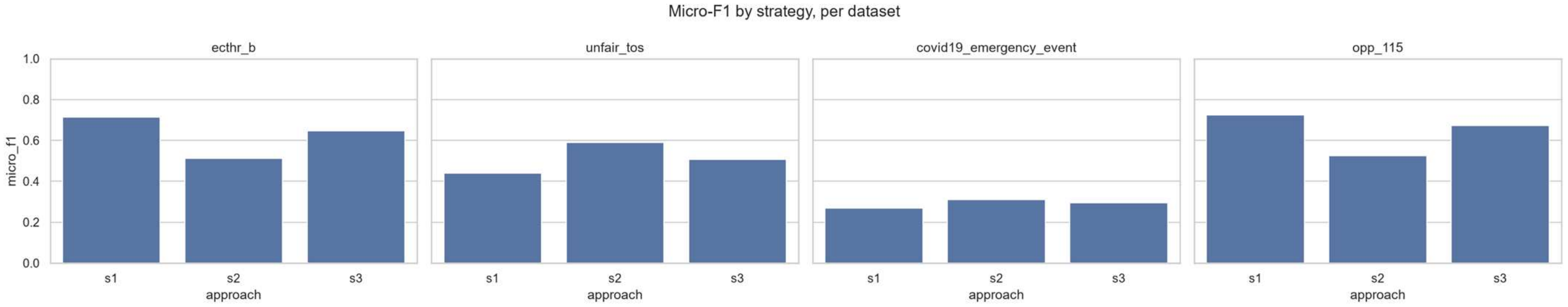

Fig. 1. Micro-F1 by strategy, per dataset.

## *B. Recovering every issue at once*

Aggregate F1 blends together zero-, single-, and multi-label documents, which can hide a strategy that is systematically incomplete specifically when several issues genuinely apply. Table III restricts to documents whose gold set has 2 or more issues (ecthr_b: 351 of 1,000; opp_115: 114 of 697; covid19_emergency_event: 90 of 810; unfair_tos: only 14 of 1,607) and reports the fraction of these documents for which a strategy recovered every gold issue (“full recall rate”).

TABLE III. FULL RECALL RATE ON MULTI-LABEL DOCUMENTS.

| Dataset | n (>=2 labels) | S1 | S2 | S3 |
| --- | --- | --- | --- | --- |
| ecthr_b | 351 | 0.564 | 0.889 | 0.783 |
| unfair_tos | 14 | 0.643 | 0.857 | 0.643 |
| covid19_emergency_event | 90 | 0.022 | 0.100 | 0.044 |
| opp_115 | 114 | 0.737 | 0.868 | 0.798 |

The ranking is consistent across all datasets (Fig. 2): S2 achieves the highest full-recall rate (0.889, 0.857, 0.100, 0.868), followed by S3 (0.783, 0.643, 0.044, 0.798) and S1 (0.564, 0.643, 0.022, 0.737). Notably, this ordering is the reverse of the overall micro-F1 ranking on ecthr_b and opp_115. On the multi-label documents in ecthr_b, S1 predicts an average of 2.42 labels per document, close to the gold average of 2.28, yet still misses individual gold labels. In contrast, S2 predicts 4.48 labels on average, substantially exceeding the gold average. This more aggressive prediction strategy improves recovery of the complete gold label set, but at the cost of considerable over-prediction.

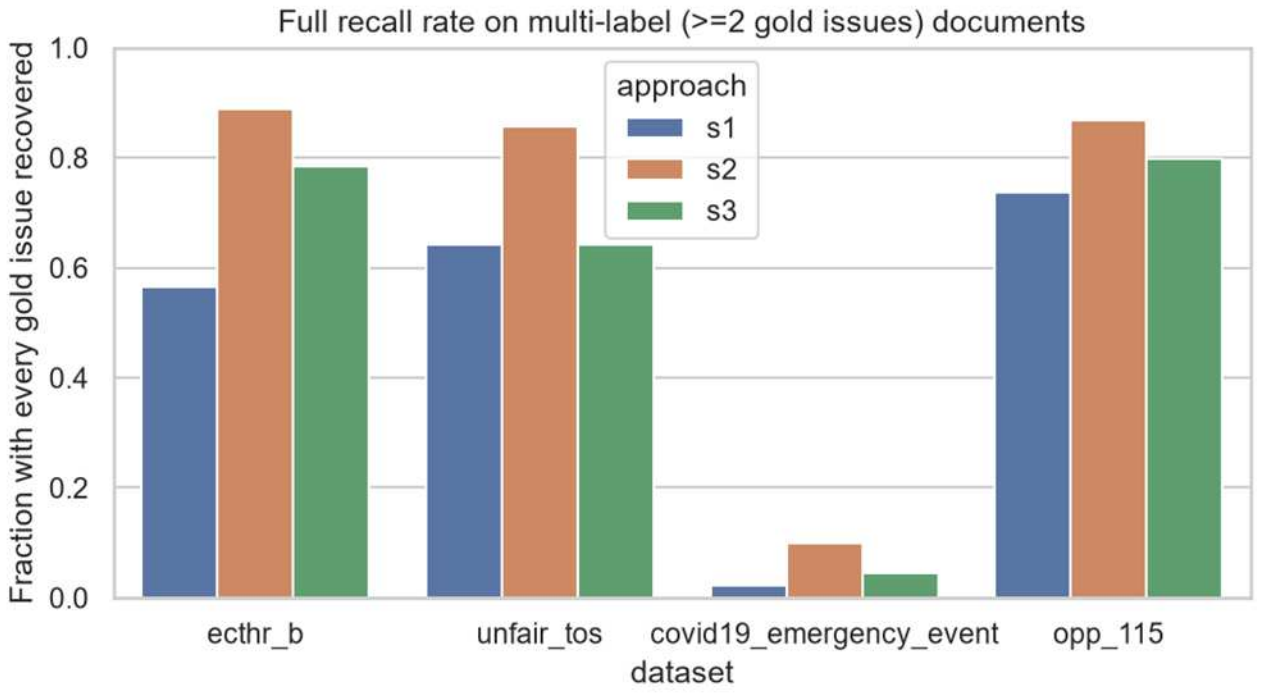

Fig. 2. Full recall rate on multi-label (2+ gold issues) documents.

## *C. Zero-label handling (RQ2)*

Fig. 3 reports the false-positive rate on zero-label documents, measuring how often a strategy predicts at least one issue when none is present. ecthr_b contains only 14 such documents out of 1,000, and all three strategies perform poorly: S1 and S2 produce false positives in 92.9% of cases, while S3 does so in 100%. The two larger short-text datasets show no consistent winner. On unfair_tos (1,435 zero-label sentences), S2 achieves the lowest false-positive rate (12.5%), compared with S3 (19.0%) and S1 (27.4%). On covid19_emergency_event (314 zero-label sentences), however, the ranking reverses: S1 performs best (17.8%), followed by S3 (19.4%) and S2 (27.4%). opp_115 contains no zero-label documents by construction, as every segment describes at least one data practice, and therefore cannot be evaluated on this metric.

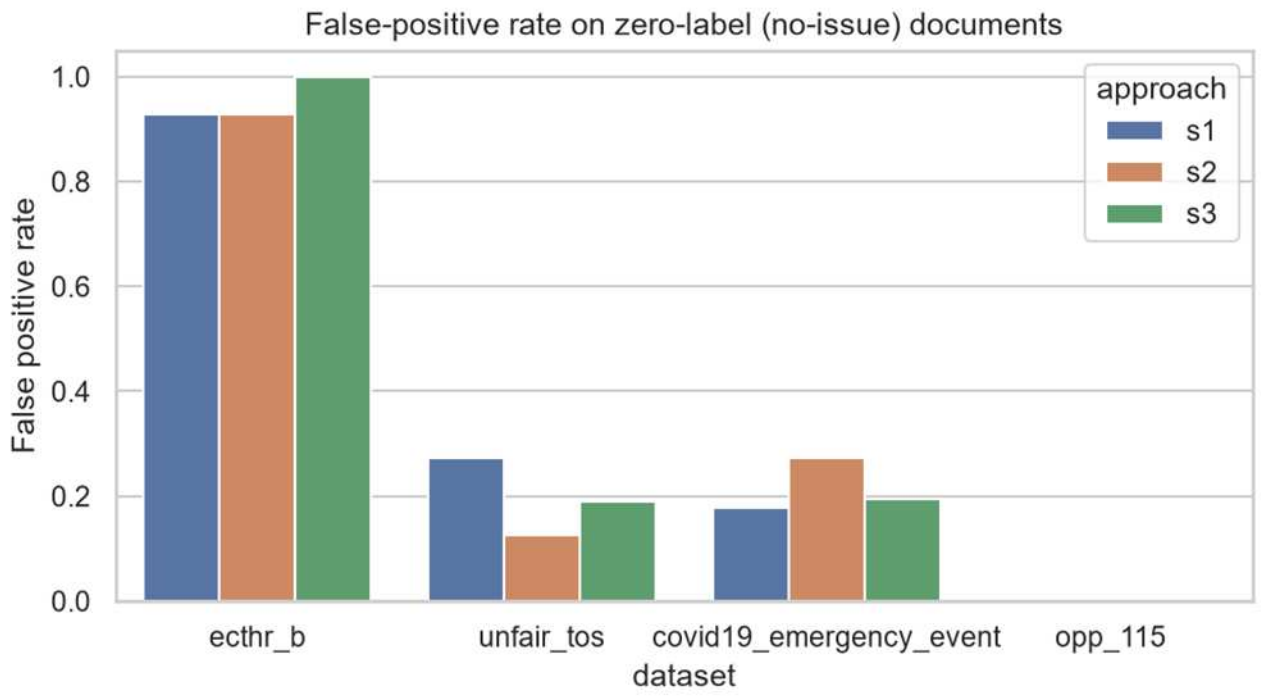

Fig. 3. False-positive rate on zero-label (no-issue) documents.

## *D. Cost and latency (RQ1, RQ4)*

As expected from Table I, S2's k independent calls make it the most expensive strategy throughout (Fig. 4). On the three short-text datasets, S2 uses roughly 3-4x the tokens per document of S1 or S3 (e.g. unfair_tos: 3,067 tokens/doc for S2 versus 982 for S1 and 1,091 for S3) and 4-6x the wall-clock time. The gap is far larger on ecthr_b, whose case-facts sections are long: S2 uses 24,272 tokens per document on average -- 7.6x S1's 3,189 and 7.0x S3's 3,471 -- and takes 12.8 seconds per document on average, versus 1.8s for S1 and 3.5s for S3. This confirms that S2's cost disadvantage compounds with document length (RQ4), since each of its k calls resends the full document text. S1 and S3 share one call per document; they differ mainly in completion length, since S3's structured per-issue output is longer (e.g. ecthr_b completion tokens: 578,620 total for S3 versus 242,036 for S1).

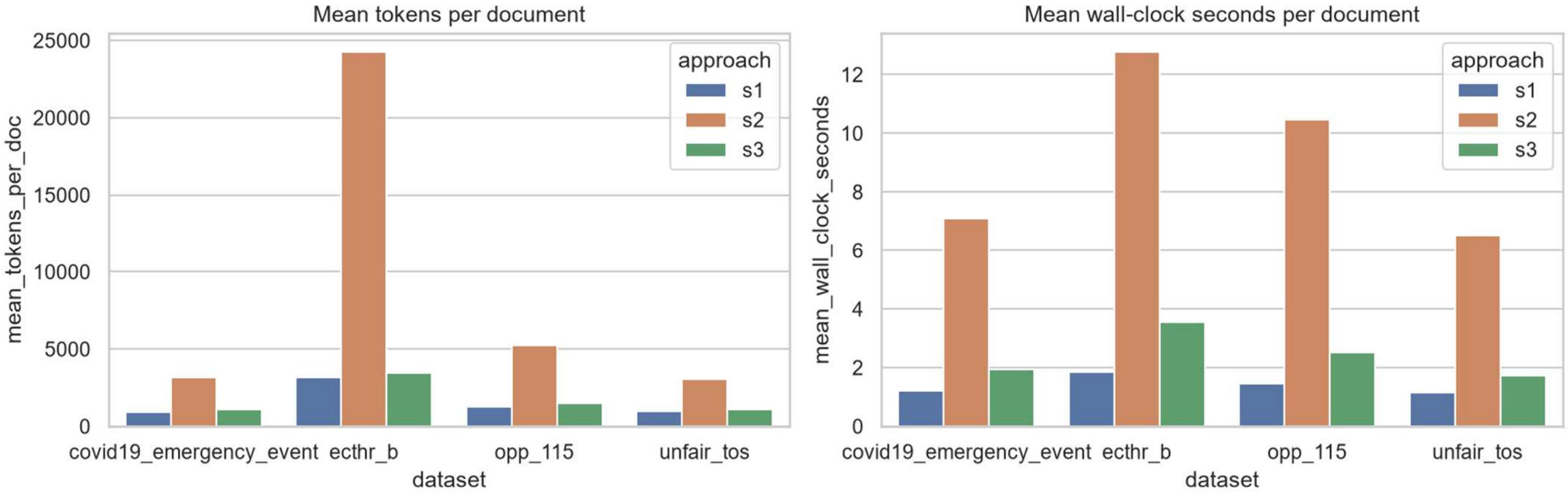

Fig. 4. Mean tokens and mean wall-clock seconds per document, by strategy and dataset.

### *E. Score calibration and discrimination (RQ5)*

TABLE IV. AUROC OF ISSUE SCORES AGAINST GOLD LABELS, BY STRATEGY AND DATASET.

| Dataset | S1 AUROC | S2 AUROC | S3 AUROC |
| --- | --- | --- | --- |
| ecthr_b | 0.938 | 0.841 | 0.922 |
| unfair_tos | 0.983 | 0.391 | 0.715 |
| covid19_emergency_event | 0.664 | 0.393 | 0.552 |
| opp_115 | 0.965 | 0.759 | 0.793 |

S1 is the best-calibrated and most discriminative strategy on three of four datasets: AUROC of 0.938 (ecthr_b), 0.983 (unfair_tos), and 0.965 (opp_115), with correspondingly low Expected Calibration Error (ECE: 0.057, 0.032, 0.044). S2 is consistently the worst: AUROC falls to 0.841 (ecthr_b), 0.391 (unfair_tos -- barely better than chance), and 0.759 (opp_115), with ECE 3-20x higher than S1's on every dataset (e.g. unfair_tos: 0.953 for S2 versus 0.032 for S1). S3 sits between the two on every dataset except covid19_emergency_event, where S1 (AUROC 0.664), S3 (0.552), and S2 (0.393) are closer together and all weaker than on the other three datasets.

## VI. DISCUSSION AND CONCLUSION

The results in Section 5 show a consistent tension between two different notions of “classification quality” that both matter to a legal reviewer.

S1 shows the strongest overall micro-F1 performance, ranking first on two of the four datasets and remaining close to S2 and S3 on the other two, despite ranking last. It also provides the strongest discrimination and calibration. These properties are particularly important when confidence scores are used to prioritize documents for further review. However, this strength comes at the expense of completeness. Across all four datasets, S1 has the lowest full-recall rate on multi-label documents. The gap is substantial on *ecthr_b*, *unfair_tos*, and *opp_115*, where S1 trails S2 by 13–33 percentage points, and the same ordering persists on *covid19_emergency_event*. This supports the qualitative pattern that motivated our study: when asked to make a single holistic judgment across all issues, the model tends to favor a dominant issue while overlooking additional applicable ones. The consistency of this pattern across datasets suggests that this is not an artifact of a particular issue pair or dataset, but a consequence of the holistic decision strategy itself.

S2 shows the opposite behavior. It achieves the highest full-recall rate on every dataset, making it the most effective strategy when the primary goal is to recover every applicable issue. Part of this advantage, however, reflects a greater tendency to predict issues positively. For example, on *ecthr_b* multi-label documents, S2 predicts an average of 4.48 labels compared with a gold average of 2.28. Its higher completeness therefore comes with substantial over-prediction, lower precision, weaker overall micro-F1 on two datasets, and substantially poorer calibration. The contrast is particularly pronounced on *unfair_tos*, where S2's AUROC falls to 0.391. Evaluating each issue independently may encourage the model to identify additional applicable issues, but without the context provided by competing labels, its confidence scores become less reliable.

S2 also imposes a substantial computational cost. Because it requires a separate model call for each issue, its cost grows with both the number of candidate issues and the amount of document text processed. On the longer *ecthr_b* documents, S2 costs approximately 7–8 times as much per document as S1 or S3, compared with roughly 3–4 times as much on the three short-text datasets. Thus, applications with strict cost or latency requirements must weigh S2's completeness advantage against a cost premium that becomes especially significant for long documents.

S3 provides a middle ground. By requiring an explicit decision for each issue while evaluating all issues within a single shared-context call, it combines elements of both S1 and S2. It achieves the second-highest multi-label full recall on all four datasets, middle-ranked overall micro-F1 on three of four datasets, and calibration that is generally better than S2 but worse than S1, while retaining the same one-call-per-document structure as S1. This finding directly addresses the central design question introduced in Section 3: explicit per-issue reasoning improves completeness without requiring independent model calls for every issue. S3 does not fully match S2's recall or preserve all of S1's calibration quality, but it offers a practical compromise between completeness, score reliability, and computational cost.

The multi-label results also illustrate why aggregate micro-F1 alone may be insufficient for evaluating legal issue classification. On *ecthr_b*, for example, S2 recovers the complete gold label set in 88.9% of the 351 multi-label cases, compared with 78.3% for S3 and 56.4% for S1. The same ordering holds on *unfair_tos* and *opp_115*, although all three strategies perform poorly on *covid19_emergency_event*. In applications where missing an applicable issue is more consequential than reviewing an additional false positive, such as compliance or risk screening, this completeness difference may be more important than aggregate micro-F1 suggests. Under such conditions, S2 or S3 may therefore be preferable to S1 despite their weaker aggregate classification performance.

For RQ2, no strategy consistently performs best at handling documents with no applicable issue. On *ecthr_b*, where only 14 of 1,000 documents have an empty gold label set, all three strategies produce false positives in 93–100% of these cases. On datasets with more zero-label examples, the relative performance reverses: S2 performs best on *unfair_tos*, whereas S1 performs best on *covid19_emergency_event*. We therefore find no evidence that any strategy consistently handles the “no issue applies” case better than the others. Instead, performance may depend on dataset characteristics, including the prevalence of zero-label examples. This behavior cannot be evaluated on *opp_115*, where every segment contains at least one annotated data practice by construction.

Taken together, the results do not identify a universally superior prompting strategy. Rather, they expose a design trade-off. S1 is preferable when calibrated confidence scores and overall discrimination are most important; S2 is preferable when maximizing issue-level completeness justifies additional false positives and substantially higher inference cost; and S3 offers a balanced alternative when completeness matters but cost and shared cross-issue context must also be preserved.

Overall, these results argue against a single "best" strategy and for matching the strategy to what the application needs most:

- If token usage (and cost) is the dominant constraint, S2 is not a realistic option, since its cost scales with document length and can run several times higher than S1 or S3. S1 is the best choice here: it is the cheapest of the three and gives the best-calibrated confidence scores. S3 is a reasonable middle option at the same per-call cost as S1, trading a modest increase in completion length for noticeably better multi-label completeness than S1.

- If completeness matters most, that is, missing an applicable issue is costly, over-predicting extra issues is acceptable, and cost is not a limiting factor, S2 is the best choice: it recovers the full gold label set most often across every dataset we tested. S3 is the practical alternative when cost must still be kept close to S1's, trading some of S2's completeness advantage for a large reduction in cost.

- If a single, well-calibrated confidence score per issue is what the application actually consumes, for example to rank or prioritize documents for human review rather than just produce a yes or no decision, S1 is the strongest choice: it is consistently the best-calibrated and most discriminative of the three strategies.

- If zero-label documents are common in the corpus, caution is warranted: none of the three strategies consistently handles these cases well, and further prompt optimization may be needed to improve zero-label recognition.

- If documents are typically very long, as in ecthr_b's case-facts sections, S2's cost disadvantage is magnified further, since every one of its k calls resends the full document text, making S1 or S3 considerably more attractive on cost grounds even when completeness still favors S2 in principle.

## VII. Future Work and Acknowledgment

Future work includes comparing additional LLMs, varying issue-definition quality, testing robustness to label order and definition paraphrasing, checking the faithfulness of each strategy's rationale and gathering human ratings of explanation usefulness, and larger issue sets.

The authors acknowledge the use of Claude (Anthropic) to assist with reviewing, editing, and formatting this manuscript.

## References

[1] G. Tsoumakas and I. Katakis, “Multi-label classification: An overview,” Int. J. Data Warehousing Mining, 2007.

[2] J. Read, B. Pfahringer, G. Holmes, and E. Frank, “Classifier chains for multi-label classification,” Machine Learning, 2011.

[3] M.-L. Zhang and Z.-H. Zhou, “A review on multi-label learning algorithms,” IEEE Trans. Knowl. Data Eng., 2014.

[4] I. Chalkidis et al., “LexGLUE: A benchmark dataset for legal language understanding in English,” in Proc. ACL, 2022.

[5] D. Hendrycks et al., “CUAD: An expert-annotated NLP dataset for legal contract review,” in Proc. NeurIPS Datasets and Benchmarks, 2021.

[6] N. Guha et al., “LegalBench: A collaboratively built benchmark for measuring legal reasoning in large language models,” in Proc. NeurIPS Datasets and Benchmarks, 2023.

[7] I. Chalkidis et al., “LEGAL-BERT: The muppets straight out of law school,” in Findings of EMNLP, 2020.

[8] T. Brown et al., “Language models are few-shot learners,” in Proc. NeurIPS, 2020.

[9] J. Wei et al., “Chain-of-thought prompting elicits reasoning in large language models,” in Proc. NeurIPS, 2022.

[10] X. Wang et al., “Self-consistency improves chain of thought reasoning in language models,” in Proc. ICLR, 2023.

[11] Z. Zhao et al., “Calibrate before use: Improving few-shot performance of language models,” in Proc. ICML, 2021.

[12] Y. Lu et al., “Fantastically ordered prompts and where to find them,” in Proc. ACL, 2022.

[13] C. Zheng et al., “Large language models are not robust multiple choice selectors,” in Proc. ICLR, 2024.

[14] S. Kadavath et al., “Language models (mostly) know what they know,” arXiv preprint, 2022.

[15] K. Tian et al., “Just ask for calibration: Strategies for eliciting calibrated confidence scores from language models,” in Proc. EMNLP, 2023.

[16] M. Xiong et al., “Can LLMs express their uncertainty? An empirical evaluation of confidence elicitation in LLMs,” in Proc. ICLR, 2024.

[17] G. Tziafas, E. de Saint-Phalle, W. de Vries, C. Egger, and T. Caselli, “A multilingual approach to identify and classify exceptional measures

against COVID-19,” in Proc. Natural Legal Language Processing Workshop, 2021, pp. 46-62.

[18] S. Wilson et al., “The creation and analysis of a website privacy policy corpus,” in Proc. ACL, 2016, pp. 1330-1340.

[19] A. Shankar, A. Waldis, C. Bless, M. Andueza Rodriguez, and L. Mazzola, “PrivacyGLUE: A benchmark dataset for general language understanding in privacy policies,” Applied Sciences, vol. 13, no. 6, 2023.